\documentclass[conf]{new-aiaa}
\usepackage{latexml}

\usepackage[utf8]{inputenc}
\usepackage{graphicx}
\usepackage{amsmath}
\usepackage{bm}
\usepackage{siunitx}
\usepackage{longtable,tabularx}
\usepackage{xcolor}
\usepackage{url}
\usepackage{needspace}
\usepackage{placeins}  %
\hypersetup{colorlinks=true, linkcolor=black, citecolor=black, urlcolor=black}
\providecommand{\doi}[1]{\url{https://doi.org/#1}}

\graphicspath{{figures/}}

\title{Flow Matching-Based Surrogate Model for Solar-Perturbed Lunar Flyby Tours}

\iflatexml
\author{Hirotaka Okada\footnote{Ph.D.
Candidate, Department of Aeronautics and Astronautics, 7-3-1 Hongo, Bunkyo-ku; okada@space.t.u-tokyo.ac.jp.}\\ {The University of Tokyo, Tokyo 113-8656, Japan}
\and Naoya Ozaki\footnote{Associate Professor, Department of Spacecraft Engineering, Institute of Space and Astronautical Science, 3-1-1 Yoshinodai, Chuo-ku.}\\ {Japan Aerospace Exploration Agency, Sagamihara, Kanagawa 252-5210, Japan}
\and Yosuke Kawabata\footnote{Assistant Professor, Department of Aerospace Engineering, Furo-cho, Chikusa-ku.}\\ {Nagoya University, Nagoya, Aichi 464-8603, Japan}
\and Satoshi Ikari\footnote{Associate Professor, Department of Aeronautics and Astronautics, 7-3-1 Hongo, Bunkyo-ku.}\\ {The University of Tokyo, Tokyo 113-8656, Japan}
\and Ryu Funase\footnote{Associate Professor, Department of Aeronautics and Astronautics, 7-3-1 Hongo, Bunkyo-ku.}\\ {The University of Tokyo, Tokyo 113-8656, Japan}}
\else
\author{Hirotaka Okada\footnote{Ph.D.
Candidate, Department of Aeronautics and Astronautics, 7-3-1 Hongo, Bunkyo-ku; okada@space.t.u-tokyo.ac.jp.}}
\affil{The University of Tokyo, Tokyo 113-8656, Japan}
\author{Naoya Ozaki\footnote{Associate Professor, Department of Spacecraft Engineering, Institute of Space and Astronautical Science, 3-1-1 Yoshinodai, Chuo-ku.}}
\affil{Japan Aerospace Exploration Agency, Sagamihara, Kanagawa 252-5210, Japan}
\author{Yosuke Kawabata\footnote{Assistant Professor, Department of Aerospace Engineering, Furo-cho, Chikusa-ku.}}
\affil{Nagoya University, Nagoya, Aichi 464-8603, Japan}
\author{Satoshi Ikari\footnote{Associate Professor, Department of Aeronautics and Astronautics, 7-3-1 Hongo, Bunkyo-ku.} and Ryu Funase\footnote{Associate Professor, Department of Aeronautics and Astronautics, 7-3-1 Hongo, Bunkyo-ku.}}
\affil{The University of Tokyo, Tokyo 113-8656, Japan}
\fi

\hypersetup{pdftitle={Flow Matching-Based Surrogate Model for Solar-Perturbed Lunar Flyby Tours}, pdfauthor={Hirotaka Okada, Naoya Ozaki, Yosuke Kawabata, Satoshi Ikari, Ryu Funase}}
\begin{document}

\maketitle

\begin{abstract}
As commercial lunar deliveries increase opportunities for missions to the Moon, expectations are growing for low-cost missions that exploit solar-perturbed lunar flybys.
A tour of such flybys chains Moon-to-Moon legs, and a tour search evaluates many candidate legs at every flyby, each requiring a costly trajectory optimization under multibody dynamics.
Conventional neural networks avoid this cost but return one answer per query, whereas a leg's boundary conditions admit several solution families.
This paper proposes a generative surrogate in the planar Sun--Earth circular restricted three-body problem.
Given boundary conditions, a conditional flow matching model samples legs of several families as collocation vectors.
Within a root-mean-square distance of 10\textsuperscript{4}~km, 256 samples as generated recall on average 97.5\% of the legs optimized at an unseen test condition, and 256 legs retrieved from the nearest training conditions recall 13.1\%.
The samples are screened by their constraint residual without propagation, and a beam search corrects only the leading candidates and chains them into tours.
For three benchmarks modeled on past and planned missions, the beam search builds tours in seconds on one graphics processor after offline training, finding better tours than with retrieved legs in 71 to 84\% of the test cases.
\end{abstract}

\needspace{8\baselineskip}
\section*{Nomenclature}

{\renewcommand\arraystretch{1.0}
\noindent%
\begin{longtable*}{@{}l @{\quad=\quad} l@{}}
$B$ & maximum number of partial tours selected at each depth of the beam search \\
$\bm c$ & condition vector of a leg \\
$K$ & number of samples drawn per condition \\
$M$ & minimum number of arrival targets per partial tour \\
$N_\mathrm{c}$, $N_\mathrm{p}$ & numbers of collocation nodes per phase and of phases per leg \\
$\bm r_\mathrm{M}$ & position of the Moon, LU \\
$\bm r_\mathrm{sc}$ & position of the spacecraft, LU \\
$s$ & fictitious time of the Sundman transformation, TU/LU \\
$t$, $t_0$, $t_\mathrm{f}$ & time, time at the first node of a leg, and flight time, TU \\
$\bm u$ & Levi-Civita coordinates of the spacecraft, LU$^{1/2}$ \\
$\bm v_\mathrm{M}$ & velocity of the Moon, VU \\
$\bm v_\mathrm{sc}$ & velocity of the spacecraft, VU \\
$v_\infty$, $\bm v_\infty$ & magnitude and vector of the hyperbolic excess velocity relative to the Moon, VU \\
$x$, $y$ & coordinates in the Sun--Earth rotating frame, LU \\
$\bm z$ & collocation vector of a leg \\
$\alpha$ & signed pump angle, rad \\
$\Delta V$ & total velocity change of a leg, $\sum_i\|\Delta\bm V_i\|$, VU \\
$\Delta\bm V_i$ & velocity change of the impulse at phase boundary $i$, VU \\
$\bm\zeta$ & latent vector \\
$\theta_\mathrm{s}$ & Sun--Earth--Moon angle at departure (solar phase), rad \\
$\xi$, $\eta$ & nonrotating Earth-centered Cartesian coordinates, LU \\
$\bm\rho$, $\bar\rho$ & residual of the equality constraints and scaled residual \\
$\tau$ & flow time of the flow matching model \\
$\omega_\odot$ & angular rate of the Sun, rad/TU \\
\multicolumn{2}{@{}l}{Subscripts and superscripts}\\
arr, dep & arrival at, and departure from, the Moon \\
$\ell$ & leg index within a tour \\
$(\cdot)^\top$ & transpose
\end{longtable*}}
\setcounter{table}{0}

\section{Introduction}
\label{sec:intro}

\lettrine{R}{epeated} lunar flybys with the solar perturbation can reshape the energy and phase of a spacecraft orbit with little propellant~\cite{Lantoine2014}.
The trajectories of the International Cometary Explorer~\cite{Farquhar2001}, Nozomi~\cite{Kawaguchi1995}, the Solar Terrestrial Relations Observatory~\cite{Dunham2009}, and the secondary-payload CubeSat EQUULEUS~\cite{Oguri2020} included solar-perturbed transfers between successive lunar flybys~\cite{Lantoine2014}.
As commercial payload deliveries to the lunar surface, such as those of NASA's Commercial Lunar Payload Services~\cite{Niles2025}, add rideshare launches toward the Moon~\cite{Sekine2025}, low-cost missions that use such flybys are expected to increase.

\begin{figure}[hbt!]
  \centering
  \includegraphics[width=0.5\textwidth]{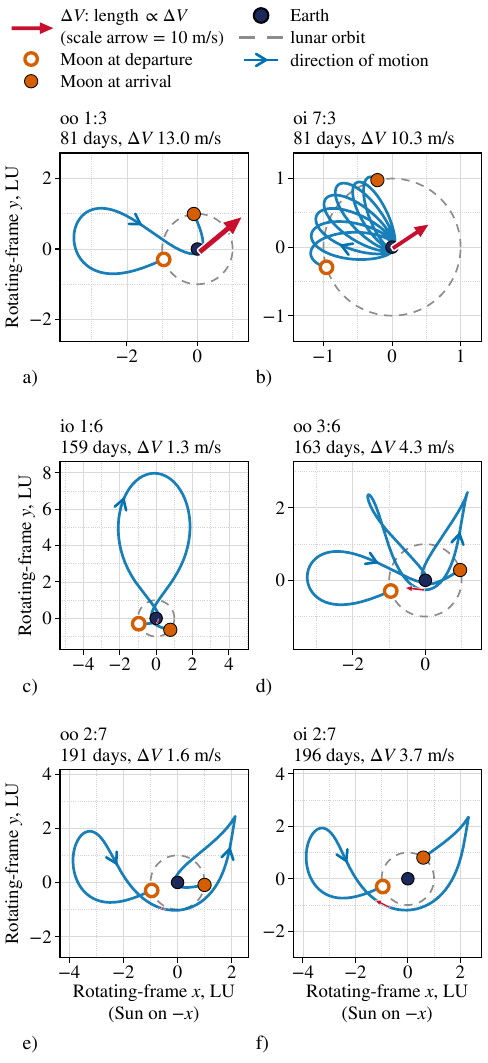}
  \caption{Legs of six families at one condition, panels at their own scales;
  oi 7:3:
  outbound at departure, inbound at arrival, seven apogees, three lunar revolutions.}
  \label{fig:m2m_multimodal}
\end{figure}

A transfer between two lunar flybys is called a Moon-to-Moon transfer, or leg, and legs joined at these flybys form a tour.
The problem of finding a leg belongs to the subclass of two-point boundary-value problems whose solution need not be unique.
Impulsive maneuvers along the way let legs of several families, which differ in shape, reach the same arrival excess speed, so one set of boundary conditions, hereafter called a condition, admits several optimized legs (six in Fig.~\ref{fig:m2m_multimodal}).
Each family is recovered by nonlinear programming only from an initial guess inside its basin of convergence~\cite{Betts2010}, so tour design must run, for every possible launch date, a computationally expensive tree search that optimizes at least one leg per family at every flyby~\cite{Ozaki2022,Sekine2025}.
For EQUULEUS, a grid search of $2.25\times10^6$ propagated trajectories preceded the transfer optimization for one notional launch state~\cite{Oguri2020}.
The transfer had to be computed and optimized for every launch candidate, and this work was completed only for the most likely launch dates of two launch periods~\cite{Nakajima2023}.
This paper replaces these optimizations with samples from a learned surrogate.

Because solar perturbation makes two-body Lambert arcs inaccurate for lunar flybys beyond flight times of about two months, Lantoine and McElrath~\cite{Lantoine2014} and García Yárnoz et al.~\cite{Yarnoz2016} computed ballistic legs in the planar Sun--Earth circular restricted three-body problem by continuation, and Chen~\cite{Chen2023} by a grid search completed by continuation;
these studies sorted the legs into families.
Tour searches have chained stored legs by tree or graph search~\cite{Yarnoz2016,rubinsztejn2022chaining,Wang2026}.
A stored leg, however, meets only its own boundary conditions, so at any other condition its total $\Delta V$ and flight time are known only after the leg is corrected.
Sekine et al.~\cite{Sekine2025} instead solved ballistic legs online by a genetic algorithm in a Monte Carlo tree search, which optimizes every candidate and takes 1.3 to 84~h per search, too slow to repeat for every possible launch date.
Neural networks have replaced part of the transfer evaluation as surrogate models~\cite{Li2019}:
Ozaki et al.~\cite{Ozaki2022} regressed the $\Delta V$, flight time, and final $v_\infty$ of each flyby block to rank beam-search candidates for asteroid flyby cyclers.
Such a regression returns one answer per query, about the average of the solutions when there are several~\cite{Bishop1994}.

Generative models such as conditional variational autoencoders, used for trajectory design in Ref.~\cite{Li2023}, and diffusion models~\cite{Ho2020,Karras2022} start each sample from random noise and can therefore represent several solutions for one input;
flow matching can train along straight paths from noise to data and generate samples in few integration steps~\cite{Lipman2022,Liu2022}, and hard-constrained samplers built on it satisfy constraints exactly but correct every sample~\cite{Utkarsh2025,LiAlimAzizan2025}.
In trajectory design, such models have proposed initial guesses for optimization~\cite{Li2024,Graebner2025,Briden2025}, produced approximate periodic orbits that multiple shooting then corrects~\cite{Litteri2026}, and sampled ballistic Earth--Mars transfers without conditioning~\cite{Presser2024}.
Among them, Graebner and Beeson~\cite{Graebner2025} screened diffusion samples by propagating them before optimization, for transfers between fixed orbits conditioned only on the maximum thrust.
Clark and Scheeres~\cite{Clark2026} represented several families of periodic orbits with one network and also corrected them by multiple shooting.
A tour search compares many candidate legs at each condition it reaches but can afford to optimize only a few of them.
Its candidates must therefore meet three requirements: they must be generated quickly, cover several families at any condition, and be accurate enough for the search to choose, before any optimization, the few worth refining.
No preceding method has been shown to meet all three.

This paper hypothesizes that a conditional generative model trained on optimized legs can propose candidates that meet these requirements:
legs generated in milliseconds, of several families at a queried condition, and close enough to optimized legs to be screened and ranked as generated and then corrected instead of optimized.
Correcting a candidate here means removing its constraint residual.
The paper tests the hypothesis with a conditional flow matching surrogate in the planar Sun--Earth circular restricted three-body problem.
The contributions are the following:
\begin{enumerate}
  \item Candidate generation:
  a conditional flow matching model in a principal-component latent space, with a learned decoder term, generates 256 candidate legs of several families for one condition in 6.6~ms on one graphics processor.
  Because the legs are collocation vectors, they are screened by their constraint residual without propagation.
  At test conditions unseen in training, with a match threshold of $10^4$~km in root-mean-square distance,
  they recall on average 97.5\% of the legs optimized there, whereas 256 legs retrieved from the nearest training conditions recall 13.1\% (Secs.~\ref{sec:database}--\ref{sec:postproc} and \ref{sec:recall}--\ref{sec:cost}).
  \item Tour design: without retraining,
  beam searches that correct only their leading candidates and rank partial tours by the corrected values assemble tours for three goals (capture, escape, and largest $v_\infty$) in seconds on one graphics processor.
  With the surrogate, they find better tours than with retrieved legs in 71 to 84\% of 100 initial solar phases per goal (Secs.~\ref{sec:search} and \ref{sec:correction}--\ref{sec:tourcmp}).
\end{enumerate}

\section{Fundamentals}
\label{sec:background}

\subsection{Dynamical Model}
\label{sec:dynamics}

\begin{figure}[hb!]  %
  \centering
  \includegraphics[width=0.5\textwidth]{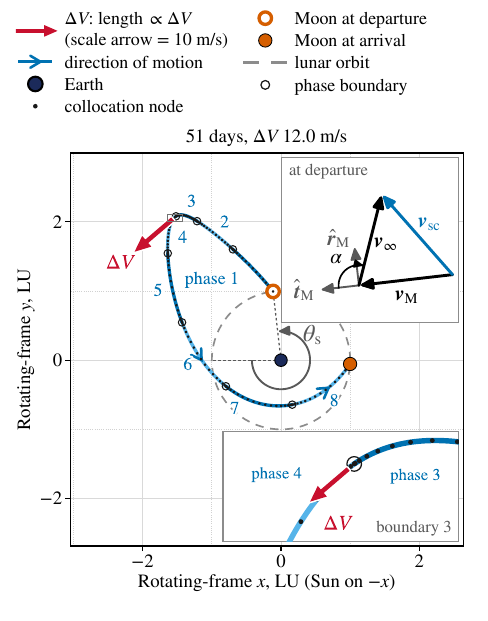}
  \caption{Example Moon-to-Moon leg with its phases and nodes (insets: velocity triangle at departure, boundary 3 magnified).}
  \label{fig:setup}
\end{figure}

Legs are modeled in the planar Sun--Earth circular restricted three-body problem, in nonrotating Earth-centered coordinates $\bm r_\mathrm{sc}=[\xi,\eta]^\top$ of the spacecraft, with the Moon as a massless flyby boundary on an unperturbed circular orbit.
Lunar gravity is thus neglected along a leg, and a flyby is an instantaneous rotation of $\bm v_\infty$ (Sec.~\ref{sec:search}).
Lunar flyby escapes built in this model change little when reoptimized with ephemerides and lunar gravity~\cite{Lantoine2014}.
For $v_\infty$ below 0.4~km/s, however, the neglected lunar gravity becomes significant and the model loses accuracy~\cite{Chen2023}.
Quantities are normalized by Earth--Moon units: $1$~length unit (LU)${}=384{,}400$~km, $1$~time unit (TU)${}=4.3691$~days, $1$~velocity unit (VU)${}=1.018303$~km/s, and the gravitational parameter of the Earth is $GM_\oplus=1$.
Each leg starts at a local epoch $t=0$, and the solar phase $\theta_\mathrm{s}$ is the angle from the Sun direction at that epoch to the departing Moon (Fig.~\ref{fig:setup}), so that
\begin{subequations}
\begin{align}
  \bm{r}_\mathrm{M}(t;\theta_\mathrm{s}) &= -\begin{bmatrix}\cos(\theta_\mathrm{s}+t)\\ \sin(\theta_\mathrm{s}+t)\end{bmatrix} \label{eq:moon_r}\\
  \bm{v}_\mathrm{M}(t;\theta_\mathrm{s}) &= \begin{bmatrix}\sin(\theta_\mathrm{s}+t)\\ -\cos(\theta_\mathrm{s}+t)\end{bmatrix} \label{eq:moon_v}
\end{align}
\end{subequations}
with the Sun on the negative $\xi$ axis at $t=0$; new moon is at $\theta_\mathrm{s}=0$.
The Sun, of gravitational parameter $GM_\odot$, moves on a circle of radius $R_\mathrm{SE}=1$~au${}=389.1724$~LU;
its normalized rate and position are
\begin{subequations}
\begin{align}
  \omega_\odot&=\biggl(\frac{GM_\oplus+GM_\odot}{R_\mathrm{SE}^3}\biggr)^{1/2}\approx0.07516 \label{eq:sun_rate}\\
  \bm r_\odot(t)&=-R_\mathrm{SE}\begin{bmatrix}\cos(\omega_\odot t)\\ \sin(\omega_\odot t)\end{bmatrix} \label{eq:sun_pos}
\end{align}
\end{subequations}
It perturbs the Earth-centered motion through the tidal acceleration
\begin{equation}
  \bm f_\mathrm{pert}=-\gamma\left[
    \frac{\bm r_\mathrm{sc}-\bm r_\odot}{\|\bm r_\mathrm{sc}-\bm r_\odot\|^3}
    +\frac{\bm r_\odot}{R_\mathrm{SE}^3}
  \right]
  \label{eq:solar_tidal}
\end{equation}
where $\gamma=GM_\odot/GM_\oplus=332{,}946.05$.
Trajectories are plotted in the Sun--Earth rotating frame $(x,y)$, the Earth-centered frame rotated by $-\omega_\odot t$ so that the Sun stays on the negative $x$ axis.

Because the perigee bound is checked only after optimization (Sec.~\ref{sec:database}), legs being optimized can pass close to the Earth, where the gravitational acceleration grows as $1/r^2$.
Levi-Civita coordinates $\bm u=[u_1,u_2]^\top$~\cite{LeviCivita1906} are defined by $\bm r_\mathrm{sc}=[\xi,\eta]^\top=[u_1^2-u_2^2,\,2u_1u_2]^\top$, so that $r=\|\bm r_\mathrm{sc}\|=\|\bm u\|^2$.
Combined with the Sundman transformation $\mathrm{d}t/\mathrm{d}s=r$ to a fictitious time $s$, they keep the equations of motion well conditioned near the Earth, and collocation nodes spaced in $s$ (Sec.~\ref{sec:leg}) fall closest together in time near perigee.
With primes for derivatives with respect to $s$, the state $\bm y=[u_1,u_2,u_1',u_2',t]^\top$ obeys~\cite{Hernandez2014}
\begin{subequations}
\begin{align}
  \bm y'&=\bm f(\bm y)=\begin{bmatrix}
    u_1'\\ u_2'\\
    -\dfrac{h}{2}u_1+\dfrac{r}{4}[L^\top\bm f_\mathrm{pert}]_1\\[3pt]
    -\dfrac{h}{2}u_2+\dfrac{r}{4}[L^\top\bm f_\mathrm{pert}]_2\\[3pt]
    r
  \end{bmatrix} \label{eq:F_ode}\\
\intertext{with}
  h&=\frac{1-2\|\bm u'\|^2}{r} \label{eq:h}\\
  L&=\begin{bmatrix}2u_1&-2u_2\\2u_2&2u_1\end{bmatrix} \label{eq:L}
\end{align}
\end{subequations}
where $h$ is the Kepler binding energy and $L=\partial\bm r_\mathrm{sc}/\partial\bm u$ is the Jacobian of the Levi-Civita map, so that $\bm v_\mathrm{sc}=\mathrm d\bm r_\mathrm{sc}/\mathrm dt=L\bm u'/r$.
Because $h$ is computed from the state rather than carried as a sixth state, its expression, Eq.~\eqref{eq:h}, keeps $1/r$:
the system is not regularized at a collision, which the perigee bound excludes from the database (Sec.~\ref{sec:database}).

\subsection{Moon-to-Moon Boundary-Value Problem}
\label{sec:leg}

A leg departs the Moon and returns to it; the excess velocities at departure and at arrival have the prescribed magnitudes $v_{\infty,\mathrm{dep}}$ and $v_{\infty,\mathrm{arr}}$ and free directions.
Its condition is the vector
\begin{equation}
  \bm c=[v_{\infty,\mathrm{dep}},\,v_{\infty,\mathrm{arr}},\,\theta_\mathrm{s}]^\top
  \label{eq:condition}
\end{equation}
and its boundary conditions are
\begin{equation}
  \bm b(\bm z,\bm c)=\begin{bmatrix}
    \bm{r}_\mathrm{sc}(0)-\bm{r}_\mathrm{M}(0;\theta_\mathrm{s})\\
    \|\bm{v}_\mathrm{sc}(0)-\bm{v}_\mathrm{M}(0;\theta_\mathrm{s})\|-v_{\infty,\mathrm{dep}}\\
    t_0\\
    \bm{r}_\mathrm{sc}(t_\mathrm{f})-\bm{r}_\mathrm{M}(t_\mathrm{f};\theta_\mathrm{s})\\
    \|\bm{v}_\mathrm{sc}(t_\mathrm{f})-\bm{v}_\mathrm{M}(t_\mathrm{f};\theta_\mathrm{s})\|-v_{\infty,\mathrm{arr}}
  \end{bmatrix}=\bm 0
  \label{eq:bc}
\end{equation}
with the flight time $t_\mathrm{f}$ and the collocation vector $\bm z$ of Eq.~\eqref{eq:z}.
Impulses at interior points change the orbital energy, as in V-infinity-leveraging transfers~\cite{Campagnola2010a}, and the total velocity change $\Delta V$ is minimized.

The leg is transcribed by Legendre--Gauss--Radau collocation~\cite{Garg2011}, a direct collocation method~\cite{Betts2010}.
The leg is divided in fictitious time into $N_\mathrm{p}$ consecutive phases, $k=1,\ldots,N_\mathrm{p}$ (Fig.~\ref{fig:setup}), and impulses $\Delta\bm V_i$ can act only at the $N_\mathrm{p}-1$ phase boundaries, boundary $i$ lying between phases $i$ and $i+1$;
no phase thus contains an impulse, and a boundary may carry zero impulse.
Each phase has $N_\mathrm{c}$ collocation nodes at the Legendre--Gauss--Radau points of the phase's normalized fictitious time $\sigma\in[-1,1)$ and a noncollocated end node at $\sigma=1$, the instant at which the next phase, if any, begins (Fig.~\ref{fig:setup}, lower inset).
With the constant differentiation matrix $D\in\mathbb R^{N_\mathrm{c}\times(N_\mathrm{c}+1)}$, the states $Y_k\in\mathbb R^{(N_\mathrm{c}+1)\times5}$ at the nodes of phase $k$ satisfy the defect equations
\begin{equation}
  \bm d_k=DY_k-\frac{\Delta s_k}{2}\bm f\bigl(Y_k^{\mathrm c}\bigr)=\bm 0
  \label{eq:defect}
\end{equation}
where $\bm f$ is applied row by row to the $N_\mathrm{c}$ collocation-node rows $Y_k^{\mathrm c}$ of $Y_k$, and $\Delta s_k$ is the width of phase $k$ in fictitious time.
At phase boundary $i$, the linkage equations
\begin{equation}
  \bm l_i=\begin{bmatrix}
    \bm r_\mathrm{sc}(\bm y_{i+1,0})-\bm r_\mathrm{sc}(\bm y_{i,N_\mathrm{c}})\\
    \bm v_\mathrm{sc}(\bm y_{i+1,0})-\bm v_\mathrm{sc}(\bm y_{i,N_\mathrm{c}})-\Delta\bm V_i\\
    t_{i+1,0}-t_{i,N_\mathrm{c}}
  \end{bmatrix}=\bm 0
  \label{eq:linkage}
\end{equation}
impose continuity of position and time and a velocity jump of $\Delta\bm V_i$, where the first and last rows of $Y_k$ are $\bm y_{k,0}$ and $\bm y_{k,N_\mathrm{c}}$, with times $t_{k,0}$ and $t_{k,N_\mathrm{c}}$, and $\bm r_\mathrm{sc}(\bm y)$ and $\bm v_\mathrm{sc}(\bm y)$ follow from the Levi-Civita relations of Sec.~\ref{sec:dynamics}.
Each impulse is written in regularized variables $\bm w_i=[w_{i,1},w_{i,2}]^\top$ as $\Delta\bm V_i=[w_{i,1}^2-w_{i,2}^2,\,2w_{i,1}w_{i,2}]^\top$, so that $\|\Delta\bm V_i\|=\|\bm w_i\|^2$ and $\Delta V$ is differentiable at zero impulse~\cite{Oshima2024}.

The collocation vector
\begin{equation}
  \bm z=[Y_1,\ldots,Y_{N_\mathrm{p}},\,\bm w_1,\ldots,\bm w_{N_\mathrm{p}-1},\,\Delta s_1,\ldots,\Delta s_{N_\mathrm{p}}]
  \label{eq:z}
\end{equation}
is subject to the equality constraints $\bm\rho=\bm 0$, where $\bm\rho$ stacks all $\bm d_k$, $\bm l_i$, and $\bm b$.
The flight time $t_\mathrm{f}$ is the value of $t$ at the last node. %
An optimized leg solves
\begin{equation}
  \begin{aligned}
  &\min_{\bm z}\ \Delta V=\sum_{i=1}^{N_\mathrm{p}-1}\|\bm w_i\|^2\\
  &\text{subject to}\quad \bm\rho(\bm z,\bm c)=\bm 0,\quad \Delta s_k>0,\quad t_\mathrm{f}^-\le t_\mathrm{f}\le t_\mathrm{f}^+
  \end{aligned}
  \label{eq:nlp}
\end{equation}
where $[t_\mathrm{f}^-,t_\mathrm{f}^+]$ is a window around the flight time of the initial guess (Sec.~\ref{sec:database}).
Multiple shooting integrates the equations of motion along each segment, whereas collocation imposes them as algebraic equations at the nodes~\cite{Betts2010};
because they then hold only at the nodes, a solution of Eq.~\eqref{eq:nlp} must be checked by propagating it between them.

\subsection{Flow Matching}
\label{sec:diffusion}

Trained on samples of a probability distribution, a flow matching model, like a diffusion model, draws new samples from it by transforming Gaussian noise.
\begin{figure}[hbt!]
  \centering
  \includegraphics[width=0.5\textwidth]{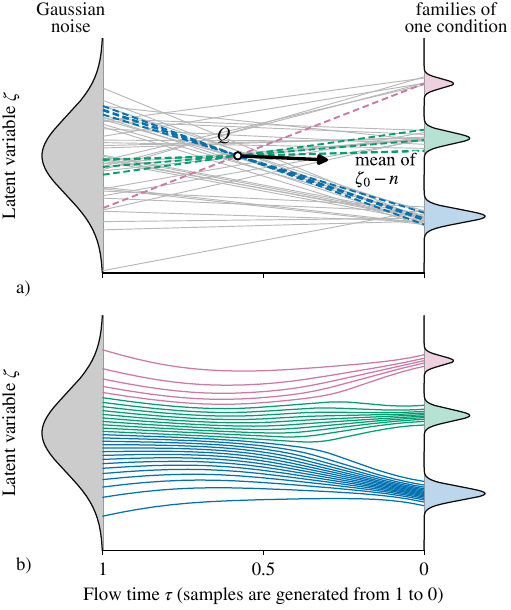}
  \caption{Flow matching in one dimension: a) straight training paths, dashed through $Q$; b) exact flow, carrying noise to each family by its probability.}
  \label{fig:fm_concept}
\end{figure}
In the rectified-flow form followed here~\cite{Liu2022,Esser2024}, a data sample $\bm\zeta_0\sim p_\mathrm{data}$ and noise $\bm n\sim\mathcal N(\bm 0,I)$, with $I$ the identity matrix, are joined by the straight path
\begin{equation}
  \bm\zeta_\tau=(1-\tau)\,\bm\zeta_0+\tau\,\bm n,\qquad 0\le\tau\le1
  \label{eq:fm_path}
\end{equation}
and a network $\bm v_\mathrm{NN}(\bm\zeta;\tau)$ is trained to predict the velocity $\bm n-\bm\zeta_0$ of this path by minimizing
\begin{equation}
  \mathbb E_{\tau,\bm\zeta_0,\bm n}\Bigl[\bigl\|\bm v_\mathrm{NN}(\bm\zeta_\tau;\tau)-(\bm n-\bm\zeta_0)\bigr\|^2\Bigr]
  \label{eq:cfm}
\end{equation}
This loss has the same gradient as the loss of a regression onto the velocity field that carries the noise distribution to $p_\mathrm{data}$~\cite{Lipman2022}.
That field, the conditional mean $\mathbb E[\bm n-\bm\zeta_0\,|\,\bm\zeta_\tau=\bm\zeta]$, averages the velocities of the training paths that cross at $\bm\zeta$ ($Q$ in Fig.~\ref{fig:fm_concept}a, plotted reversed, as followed in generation);
its flow lines, which a trained network approximates, never cross and carry noise to each mode in proportion to its probability~\cite{Liu2022} (Fig.~\ref{fig:fm_concept}b).
Samples of $p_\mathrm{data}$ are obtained by integrating
\begin{equation}
  \frac{\mathrm d\bm\zeta}{\mathrm d\tau}=\bm v_\mathrm{NN}(\bm\zeta;\tau)
  \label{eq:fm_ode}
\end{equation}
from $\bm\zeta\sim\mathcal N(\bm 0,I)$ at $\tau=1$ to $\tau=0$ in equal steps of the second-order Heun method.
A conditional model gives the network, then written $\bm v_\mathrm{NN}(\bm\zeta;\tau,\bm c)$, an additional input $\bm c$ and samples the conditional distribution $p(\bm\zeta\,|\,\bm c)$, which can have several modes, here the legs of the families of a condition.

\section{Flow Matching Surrogate Model and Its Application to Tour Design}
\label{sec:method}

\begin{figure}[hbt!]
  \centering
  \includegraphics[width=\textwidth]{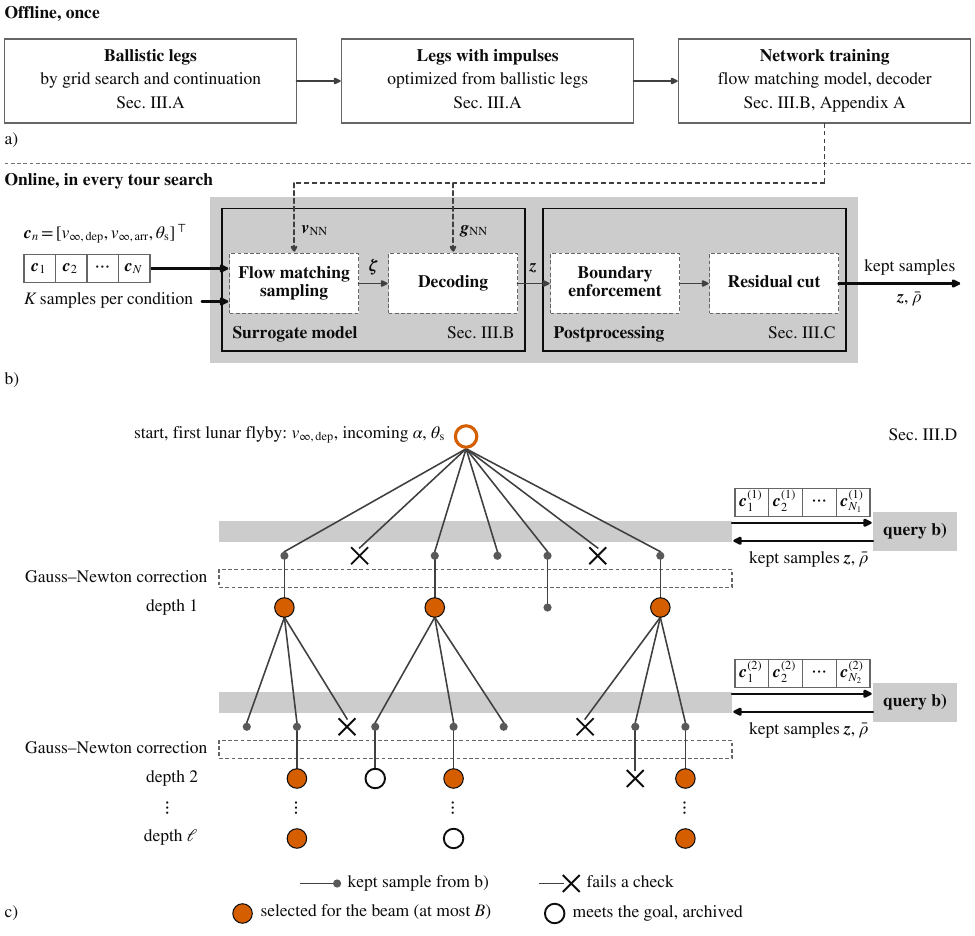}
  \caption{Surrogate in the tour search: a) offline training; b) one query for $N$ conditions; c) beam search, one query per depth, correcting leading candidates only.}
  \label{fig:block}
\end{figure}

\subsection{Leg Database}
\label{sec:database}
The surrogate is trained once on a database of optimized legs and then queried without optimization (Fig.~\ref{fig:block}).
In the database, legs of one condition form one family when they share three features (Fig.~\ref{fig:m2m_multimodal}):
the radial directions at departure and at arrival, each outbound or inbound;
the number of apogees, counted as local maxima of the distance from the Earth;
and the number of lunar revolutions, the flight time in lunar periods rounded to an integer.
Family labels follow the form of Chen~\cite{Chen2023};
the family oi 7:3, for example, is one of the six shown in Fig.~\ref{fig:m2m_multimodal}, at $v_{\infty,\mathrm{dep}}=1.40$~km/s, $v_{\infty,\mathrm{arr}}=1.26$~km/s, and $\theta_\mathrm{s}=17^\circ$.

\begin{figure}[hbt!]
  \centering
  \includegraphics[width=0.5\textwidth]{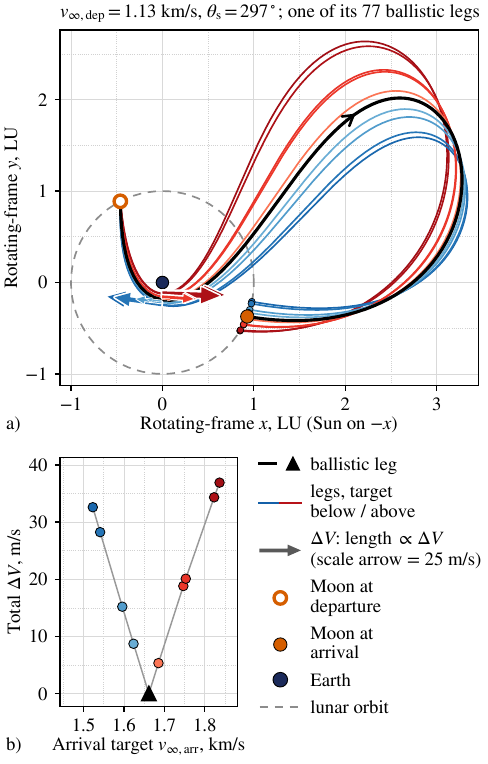}
  \caption{Legs optimized from one ballistic leg: a) the ballistic leg and the legs optimized from it; b) total $\Delta V$ against arrival target.}
  \label{fig:database}
\end{figure}

Ballistic legs, including resonant legs that circle the Earth several times between lunar flybys, are first computed by the method of Chen~\cite{Chen2023} at points of $v_{\infty,\mathrm{dep}}$ and solar phase drawn in the cells of a grid.
Each such point, called a departure point, receives target values of $v_{\infty,\mathrm{arr}}$, called arrival targets, within a range around those of its ballistic legs;
a departure point and one of its arrival targets form one condition.
For every condition, SNOPT~\cite{Gill2005} %
solves the leg problem of Eq.~\eqref{eq:nlp} from ballistic legs of the same departure point, with every $\bm w_i$ started at a small nonzero value, the impulse locations free, and the flight-time window centered on the flight time of the ballistic leg (Table~\ref{tab:config}).
Each condition lies near a ballistic leg and is solved from it, much as in a continuation in $v_{\infty,\mathrm{arr}}$, so its legs keep the shape of that ballistic leg (Fig.~\ref{fig:database}).
The database therefore holds at each condition only legs of the families that have a ballistic leg near that condition.
A leg is admitted to the database only if it passes four checks, with the thresholds of Table~\ref{tab:config}:
feasibility, with the arrival target met;
stationarity, or else a total $\Delta V$ low enough to bound its excess over the global minimum;
perigee, a radius above a bound, checked after the optimization and not imposed in Eq.~\eqref{eq:nlp};
and propagation, an independent propagation of the whole leg reaching the Moon.
In the variables $\bm w_i$, the derivative of $\Delta\bm V_i$ vanishes with the impulse, so the optimizer's multipliers are poorly determined when impulses are small, and the stationarity check, which uses them, becomes unreliable.
Each leg is therefore solved again from its first solution, with impulses below a threshold fixed at zero and the others taken as variables in place of $\bm w_i$.
This second solve minimizes $\Delta V$, each impulse smoothed near zero (Table~\ref{tab:config});
a second solution must also pass a check of its primer vector (Table~\ref{tab:config}), whose magnitude is at most 1 on an optimal impulsive trajectory~\cite{Prussing2010}, and the admitted solution of lower $\Delta V$ is kept.

Because the surrogate learns the distribution of collocation vectors (Sec.~\ref{sec:model}), one trajectory must give one vector $\bm z$, and each component of $\bm z$ must mean the same quantity in every leg.
An optimizer's solution ensures neither: $\bm u$ and $-\bm u$ give the same position, and the optimizer may leave impulses at different phase boundaries and divide the flight among the phases in different ways.
Admitted legs are therefore remeshed, without reoptimization, to a canonical form (Table~\ref{tab:config}):
the sign of $\bm u$ follows from $u_1>0$ at departure by continuity, impulses below a threshold are removed, and the phases are redistributed among the segments between the remaining impulses, with their nodes set anew.

\subsection{Flow Matching Sampling and Decoding}
\label{sec:model}

The surrogate takes the number $K$ of samples and the condition $\bm c$ of Eq.~\eqref{eq:condition}, with $\theta_\mathrm{s}$ given to the networks as $\sin\theta_\mathrm{s}$ and $\cos\theta_\mathrm{s}$ through fixed and learned sinusoidal features (Appendix~A);
it returns $K$ samples of $\bm z$ from $p(\bm z\,|\,\bm c)$ (Fig.~\ref{fig:block}b).
The arrival $v_\infty$ is an input, as in the leg problem of Eq.~\eqref{eq:nlp}, so that a tour search can choose it for each leg (Appendix~B);
the pump angles (Sec.~\ref{sec:search}) and the flight time come out of the samples.
Each leg is rotated about the Earth by $-(\theta_\mathrm{s}+\pi)$, so that the departing Moon lies on the positive $\xi$ axis at $t=0$.
The rotation, undone in decoding, turns the Sun with the leg, so it assumes no symmetry of the tidal acceleration of Eq.~\eqref{eq:solar_tidal};
it makes the motion of the Moon, and with it the boundary conditions of Eq.~\eqref{eq:bc}, the same for every $\theta_\mathrm{s}$, which then enters only through the direction of the Sun and reaches the networks as an input.
The $\bm w_i$ of each leg, defined only up to sign, are replaced by the impulses $\Delta\bm V_i$,
and the components other than the first node's $\bm u$ and $t$, which Eq.~\eqref{eq:bc}, the rotation, and $u_1>0$ fix, are standardized into $\tilde{\bm z}$.
A principal-component map sends $\tilde{\bm z}$ to the latent vector $\bm\zeta=\Lambda^{-1/2}P^\top\tilde{\bm z}$, where the columns of $P$ are the $N_\zeta$ leading eigenvectors of the covariance of $\tilde{\bm z}$ over the training legs and the diagonal matrix $\Lambda$ holds their eigenvalues, so that every latent component has unit variance.

A query takes $N$ conditions at once and processes the $K$ samples of each in a single batch (Fig.~\ref{fig:block}b).
The surrogate model takes two steps:
\begin{enumerate}
  \item Flow matching sampling:
  given $\bm c$, the velocity network $\bm v_\mathrm{NN}$ of a conditional flow matching model carries $K$ Gaussian noise vectors to latent vectors $\bm\zeta$ by integrating the flow equation, Eq.~\eqref{eq:fm_ode}, in a few Heun steps (Table~\ref{tab:config}).
  \item Decoding: each latent sample is mapped back by
  \begin{equation}
    \tilde{\bm z}=P\Lambda^{1/2}\bm\zeta+\bm g_\mathrm{NN}(\bm\zeta;\bm c)
    \label{eq:decoder}
  \end{equation}
  whose first term maps the latent vector back to the retained principal components and whose learned second term offsets the truncation to $N_\zeta$ components (Table~\ref{tab:ablation}).
  Undoing the standardization, the rotation, and the change of impulse variables gives $\bm z$.
\end{enumerate}
Both $\bm v_\mathrm{NN}$ and $\bm g_\mathrm{NN}$ are multilayer perceptrons (MLPs) with sigmoid linear unit (SiLU) activations and zero-initialized adaptive layer normalization (adaLN-Zero)~\cite{Peebles2023} (Appendix~A).

\subsection{Boundary Enforcement and Residual Cut}
\label{sec:postproc}

Two postprocessing steps without learned weights follow in the same batch (Fig.~\ref{fig:block}b):
\begin{enumerate}
  \item Boundary enforcement:
  a closed-form step moves the first and last nodes of the leg to the Moon, at departure and at the generated flight time, and scales the velocities relative to the Moon there to the prescribed $v_{\infty,\mathrm{dep}}$ and $v_{\infty,\mathrm{arr}}$, keeping their directions, so that the boundary conditions of Eq.~\eqref{eq:bc} hold (Appendix~A).
  \item Residual cut:
  because every equation of $\bm\rho$ is algebraic in $\bm z$, the residual of a sample needs no propagation;
  samples whose scaled residual $\bar\rho=\max_j|\rho_j|/\kappa_{(j)}$ exceeds a threshold $\bar\rho_\mathrm{cut}$ are discarded, where $\kappa_{(j)}$ is a normalization scale of equation $j$ (Appendix~A);
  the rest are called kept samples.
\end{enumerate}
Values of samples in Sec.~\ref{sec:results} are those after both steps unless stated otherwise.

\subsection{Application to Tour Design by Beam Search}
\label{sec:search}

Consecutive legs of a tour are joined by an unpowered flyby, modeled as an instantaneous rotation of $\bm v_\infty$ at constant magnitude.
With $\bm v_\infty=\bm v_\mathrm{sc}-\bm v_\mathrm{M}$ and the radial and along-track unit vectors $\hat{\bm r}_\mathrm{M}$ and $\hat{\bm t}_\mathrm{M}$ of the Moon, the pump angle, between $\bm v_\infty$ and the Moon's velocity, is $\arccos(\bm v_\infty\cdot\hat{\bm t}_\mathrm{M}/v_\infty)\in[0,\pi]$, and in three dimensions a crank angle completes the direction of $\bm v_\infty$~\cite{Ozaki2022}.
In the planar problem the crank angle takes only two values, given by the sign of $\bm v_\infty\cdot\hat{\bm r}_\mathrm{M}$;
on the circular lunar orbit, $\bm v_\infty\cdot\hat{\bm r}_\mathrm{M}$ is the radial velocity of the spacecraft at either end of a leg, outbound or inbound in the family labels of Sec.~\ref{sec:database}.
The signed pump angle $\alpha=\operatorname{atan2}(\bm v_\infty\cdot\hat{\bm r}_\mathrm{M},\bm v_\infty\cdot\hat{\bm t}_\mathrm{M})$ thus gives the direction of $\bm v_\infty$ in the plane (Fig.~\ref{fig:setup}, upper inset), and the rotation of $\bm v_\infty$ in a flyby, the wrapped difference of $\alpha$ across it, is at most the turn $\delta_\mathrm{max}$ that the minimum flyby radius $r_{\mathrm{p},\min}$ allows~\cite{Campagnola2010a,Sekine2025}:
\begin{equation}
  d_\mathrm{wrap}(\alpha_{\mathrm{arr},\ell},\alpha_{\mathrm{dep},\ell+1})
  \leq \delta_\mathrm{max}(v_\infty)
  =2\arcsin\frac{GM_\mathrm{M}}{GM_\mathrm{M}+r_{\mathrm{p},\min}v_\infty^2}
  \label{eq:flyby}
\end{equation}
where $d_\mathrm{wrap}(\alpha_1,\alpha_2)=\lvert((\alpha_1-\alpha_2+\pi)\bmod 2\pi)-\pi\rvert$, the Moon's gravitational parameter is $GM_\mathrm{M}=0.0123$~LU$^3$/TU$^2$, and $r_{\mathrm{p},\min}$ is the lunar radius, 1737.4~km, plus the minimum flyby altitude of the goal (Sec.~\ref{sec:tours}).
Between consecutive flybys, the solar phase advances with the flight time of the leg between them,
\begin{equation}
  \theta_{\mathrm{s},\ell+1} = \bigl(\theta_{\mathrm{s},\ell} + (1 - \omega_\odot)\,t_{\mathrm{f},\ell}\bigr) \bmod 2\pi
  \label{eq:sem_chain}
\end{equation}
so a tour is a chain of legs linked by the flyby constraint and the advance of the solar phase, Eqs.~\eqref{eq:flyby} and \eqref{eq:sem_chain}.

Multiple-flyby tours are assembled by a beam search (Fig.~\ref{fig:block}c), a breadth-first tree search that keeps a beam of at most $B$ partial tours at each depth~\cite{Ozaki2022,GarciaMateas2026};
the surrogate generates the legs at every expansion.
A partial tour ends in a flyby state $(v_\infty,\alpha,\theta_\mathrm{s})$, with $\alpha$ the incoming signed pump angle and $v_\infty$ the $v_{\infty,\mathrm{dep}}$ of the next leg, and carries its cumulative $\Delta V$ and flight time;
the problem gives the state of the first flyby.
One query expands all partial tours of a depth (Fig.~\ref{fig:block}c).
Because a tour leaves $v_{\infty,\mathrm{arr}}$ free, each partial tour whose $v_\infty$ lies in the interval of Table~\ref{tab:search}, inside the training range of departure $v_\infty$, is expanded at $M$ or more arrival targets near its flyby state, drawn from a table built from the training legs.
The kept samples are checked and ranked on their generated values by the score of the search's goal, and only the leading candidates are corrected, checked again, and reranked on their corrected values (Appendix~B).
Depths are added until no partial tour can be extended within the flight-time limit.
The tour that a search returns is the best goal-meeting tour whose legs pass the propagation check of the database (Table~\ref{tab:config}) and, on the propagated trajectories, the flyby constraint and the perigee bound.
The beam search is a heuristic: it does not guarantee the best tour~\cite{GarciaMateas2026}.

The leading candidates are corrected without propagation, because the Jacobian $J_{\bm\rho}=\partial\bm\rho/\partial\bm z$ of the algebraic residual is evaluated exactly from analytic derivatives (the cost of the correction is in Sec.~\ref{sec:cost}).
The correction is a Gauss--Newton iteration with a step length and Levenberg--Marquardt damping~\cite{Levenberg1944,Marquardt1963}, in double precision, with updates
\begin{equation}
  \bm z\leftarrow\bm z-\beta\,SJ_{\bm\rho}^\top\bigl(J_{\bm\rho}SJ_{\bm\rho}^\top+\lambda I\bigr)^{-1}\bm\rho(\bm z,\bm c)
  \label{eq:gn}
\end{equation}
where $\beta$ is a step length (Table~\ref{tab:search}) and $S$ is a diagonal matrix of squared scales of the components of $\bm z$ over database legs (Appendix~B).
With $\beta=1$, the update is the change $\delta\bm z$ that minimizes $\|J_{\bm\rho}\delta\bm z+\bm\rho\|^2+\lambda\,\delta\bm z^\top S^{-1}\delta\bm z$;
the damping starts at $\lambda=0$, where, for $J_{\bm\rho}$ of full row rank, the update is the least change in this metric that zeroes the linearized residual.
A sample thus moves to a nearby feasible leg, without its total $\Delta V$ being minimized.
For ballistic tours, the corrected legs are corrected again to zero $\Delta V$ with $v_{\infty,\mathrm{arr}}$ free.

\section{Numerical Results}
\label{sec:results}

\subsection{Database and Training}
\label{sec:dbmodel}

\begin{figure}[hbt!]
  \centering
  \includegraphics[width=0.5\textwidth]{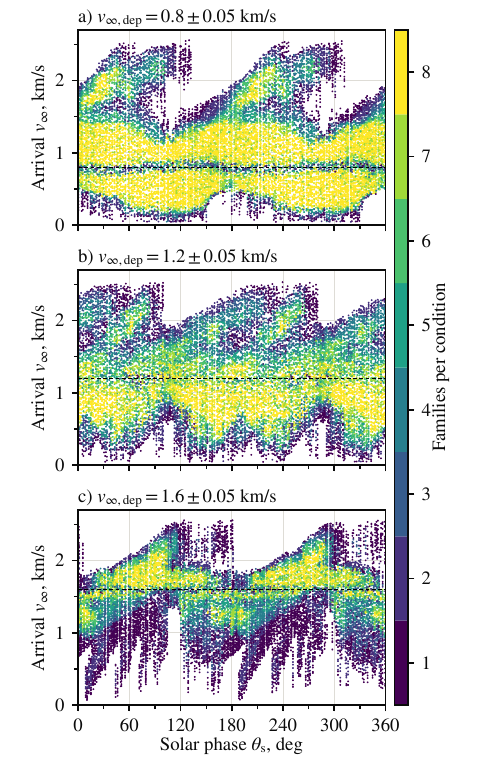}
  \caption{Families per condition of the database over solar phase and arrival $v_\infty$ in three bands of $v_{\infty,\mathrm{dep}}$, one point per condition.
  Dashed, band centers.}
  \label{fig:coverage}
\end{figure}

Legs are transcribed with $N_\mathrm{p}=8$ phases of $N_\mathrm{c}=18$ collocation nodes, so that $\bm z\in\mathbb R^{782}$ and $\bm\rho$ has 762 equations (720 defect, 35 linkage, 7 boundary).
The method of Chen~\cite{Chen2023} gave 1{,}032{,}671 ballistic legs with flight times of at most 200~days and perigee radii of at least 6600~km at 6840 departure points, whose arrival targets (Table~\ref{tab:config}) form 285{,}448 conditions, 285{,}442 of which were optimized.
\begin{table}[hbtp!]
  \caption{\label{tab:config} Settings of the database, the surrogate, and the residual cut}
  \centering
  \small
\begin{tabularx}{0.5\textwidth}{@{}l>{\raggedright\arraybackslash}X@{}}
    \hline\hline
    Item & Value \\
    \hline
    Departure points & 2 at random in each of $19\times180$ cells of 0.1~km/s in $v_{\infty,\mathrm{dep}}$ (centers 0.4--2.2~km/s) by $2^\circ$ in $\theta_\mathrm{s}$ \\
    Arrival targets & 42 per departure point on average, within 0.2~km/s of the arrival $v_\infty$ of its ballistic legs; 0.05--2.57~km/s in all \\
    Initial guesses & up to 8 ballistic legs of the departure point, nearest the target in arrival $v_\infty$ and within 0.2~km/s of it \\
    Flight time & within 5~days of that of the initial guess, at most 200~days \\
    Optimizer & SNOPT~7.6 from Julia~1.11.2; major optimality and feasibility tolerances $2\times10^{-6}$ and $10^{-8}$; forward-mode automatic differentiation \\
    Initial $\|\Delta\bm V_i\|$ & 0.1~m/s, $\bm w_i=[0.01,0]^\top$, at every phase boundary \\
    Second solve & $\|\Delta\bm V_i\|$ below 0.1~m/s fixed at zero; objective $\sum_i[\|\Delta\bm V_i\|^2+(1~\mathrm{mm/s})^2]^{1/2}$; primer-vector magnitude at most 1.02 at zero-impulse phase boundaries \\
    Admission checks & Constraint violation below $10^{-6}$; largest absolute component of the gradient of the Lagrangian, formed with the optimizer's multipliers, below $10^{-2}$ times that of the gradient of the objective, or total $\Delta V$ at most 2~m/s; perigee radius at least 6600~km \\
    Canonical form & $\|\Delta\bm V_i\|$ below $10^{-3}$~m/s removed; phases divided among the segments between impulses to minimize the largest phase width \\
    Latent dimension & $N_\zeta=64$ principal components \\
    Velocity network & width 768, 4 blocks, 19.1~million parameters; 2.25~million steps, batch 1024, learning rate $10^{-3}$; flow time logit-normal (location 0, scale 1) \\
    Decoder & width 768, 8 blocks, 35.5~million parameters; 1.31~million steps, batch 2048, learning rate $4.8\times10^{-4}$; Huber loss (threshold 0.0021); latent inputs perturbed by Gaussian noise (standard deviation 0.16) \\
    Training & Adam (AdamW~\cite{Loshchilov2019}, zero weight decay); cosine decay of the learning rate to 5\%; gradients clipped at norm 1; seed 20260926; PyTorch~2.13, CUDA~13.0 \\
    Sampling & Heun method, 4 steps \\
    Residual cut & $\bar\rho_\mathrm{cut}=0.3$ \\
    Propagation check & DOP853~\cite{Hairer1993} on the Cartesian equations, relative and absolute tolerances $10^{-12}$ and $10^{-14}$; Moon reached within 100~km with a $v_\infty$ error below 1~m/s \\
    \hline\hline
  \end{tabularx}
\end{table}
Of the resulting 1{,}492{,}919 optimizations, 1{,}368{,}194 gave admitted legs;
remeshing dropped the 52{,}547 that then failed the feasibility or propagation check, leaving 1{,}315{,}647 legs at 282{,}588 conditions.
Legs of one condition within $10^4$~km of one another in the distance of Sec.~\ref{sec:recall} are one solution reached by several optimizations;
keeping only the leg of least total $\Delta V$ of each such solution leaves 1{,}304{,}465 legs.
The median total $\Delta V$ of a leg is 10.1~m/s and the median flight time 121~days, and 89\% of the legs have a single impulse.
The minimum total $\Delta V$ of a condition has a median of 0.32~m/s where $v_{\infty,\mathrm{dep}}$ and $v_{\infty,\mathrm{arr}}$ differ by under 0.1~km/s and of 8.7~m/s where they differ by over 0.6~km/s.
The arrival $v_\infty$ that the database reaches, and its families, repeat about every $180^\circ$ of solar phase (Fig.~\ref{fig:coverage}), as the first-order symmetry of the solar perturbation implies~\cite{Lantoine2014}.
A condition has up to eight initial guesses (Table~\ref{tab:config}) and hence at most eight families in the database, and fewer as the two speeds separate (Fig.~\ref{fig:coverage}):
per condition, the medians are four legs and four families, with seven families where $v_{\infty,\mathrm{dep}}$ and $v_{\infty,\mathrm{arr}}$ differ by under 0.1~km/s and two beyond 0.6~km/s, and only 17\% of the conditions have a single family.

The 6840 departure points are split at random into 5814 training, 342 validation, and 684 test points; every leg of a test condition is therefore unseen in training.
The three sets hold 240{,}210, 14{,}078, and 28{,}300 conditions and 1{,}108{,}844, 65{,}186, and 130{,}435 legs, in the same proportions of 85, 5, and 10\% as the points.
The validation points serve only to check the residual cut and to choose the hyperparameters of the networks (Appendix~A) and the latent dimension.
Because the departure points fill the cells of a grid, test conditions sit between training conditions and measure interpolation.

Building the database occupied compute nodes, each with two 56-core Intel Xeon CPU Max 9480 processors, for about 110{,}000 core-hours.
Training the velocity network took 4.8~h on the graphics processor of one NVIDIA GH200;
training the decoder took about 5.7~h on one such processor.

\subsection{Leg-Level Evaluation}
\label{sec:legeval}

\subsubsection{Recall and Accuracy}
\label{sec:recall}

At each test point, the first eight arrival targets are drawn one in each eighth of the range of its targets.
Over the 684 test points, 5423 of these conditions have legs.
The evaluation uses 300 of them drawn at random, and the 1407 optimized legs that the database holds there, a median of five per condition, are called reference solutions.
They are the admitted legs optimized from up to eight ballistic legs per condition, neither proven global optima nor all local solutions.

A generated sample matches a reference solution when the root-mean-square distance between the two legs,
\begin{equation}
  d(\bm z_a,\bm z_b)=\Bigl[\frac{1}{200}\sum_{q=1}^{200}\bigl\|\bm r_a(\varphi_q)-\bm r_b(\varphi_q)\bigr\|^2\Bigr]^{1/2},\qquad \varphi_q=\frac{q-1}{199}
  \label{eq:match}
\end{equation}
is at most the match threshold of $10^4$~km, where $\bm r_a(\varphi)$ is the position of leg $a$ in the Sun--Earth rotating frame at the fraction $\varphi$ of its flight time, interpolated linearly between 40 points per phase evaluated on its collocation polynomials.
This distance measures closeness in shape, not dynamical feasibility.
The threshold separates distinct solutions.
Of the 65{,}593 pairs of database legs that share one of these 5423 conditions, counted before the legs of one solution were reduced to one (Sec.~\ref{sec:dbmodel}), only 0.33\% lay within it;
two-thirds of those pairs lay within 100~km and are the same leg reached by two optimizations.
When reoptimized by SNOPT with the flight time free within $\pm30\%$ of its generated value, 95.8\% of the samples within $10^4$~km of a reference solution return to it (within 30~min in flight time, 1~m/s in total $\Delta V$, and $0.5^\circ$ in arrival pump angle) and 3.4\% are not solved;
these shares are estimated from 300 samples, 100 in each of three strata of this distance, weighted by the sizes of the strata.
Recall at $K$ is the fraction of a condition's
 reference solutions matched by at least one kept sample among the $K$ drawn, averaged over the conditions.
Its 95\% confidence intervals come from 10{,}000 bootstrap resamples of the 300 test conditions,
with the trained model and the drawn samples held fixed.
Unless stated otherwise, percentages of samples at the test conditions refer to the 256 samples drawn per condition.

\begin{figure}[hbt!]
  \centering
  \includegraphics[width=0.5\textwidth]{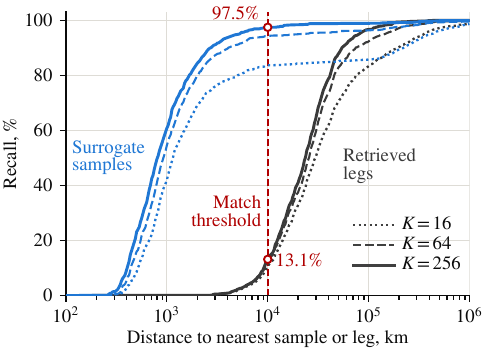}
  \caption{Recall at the 300 test conditions as the match threshold is varied (dashed, 10\textsuperscript{4}~km): surrogate samples and retrieved legs (Sec.~\ref{sec:retrieval}).}
  \label{fig:recall}
\end{figure}

\begin{figure}[hbt!]
  \centering
  \includegraphics[width=\textwidth]{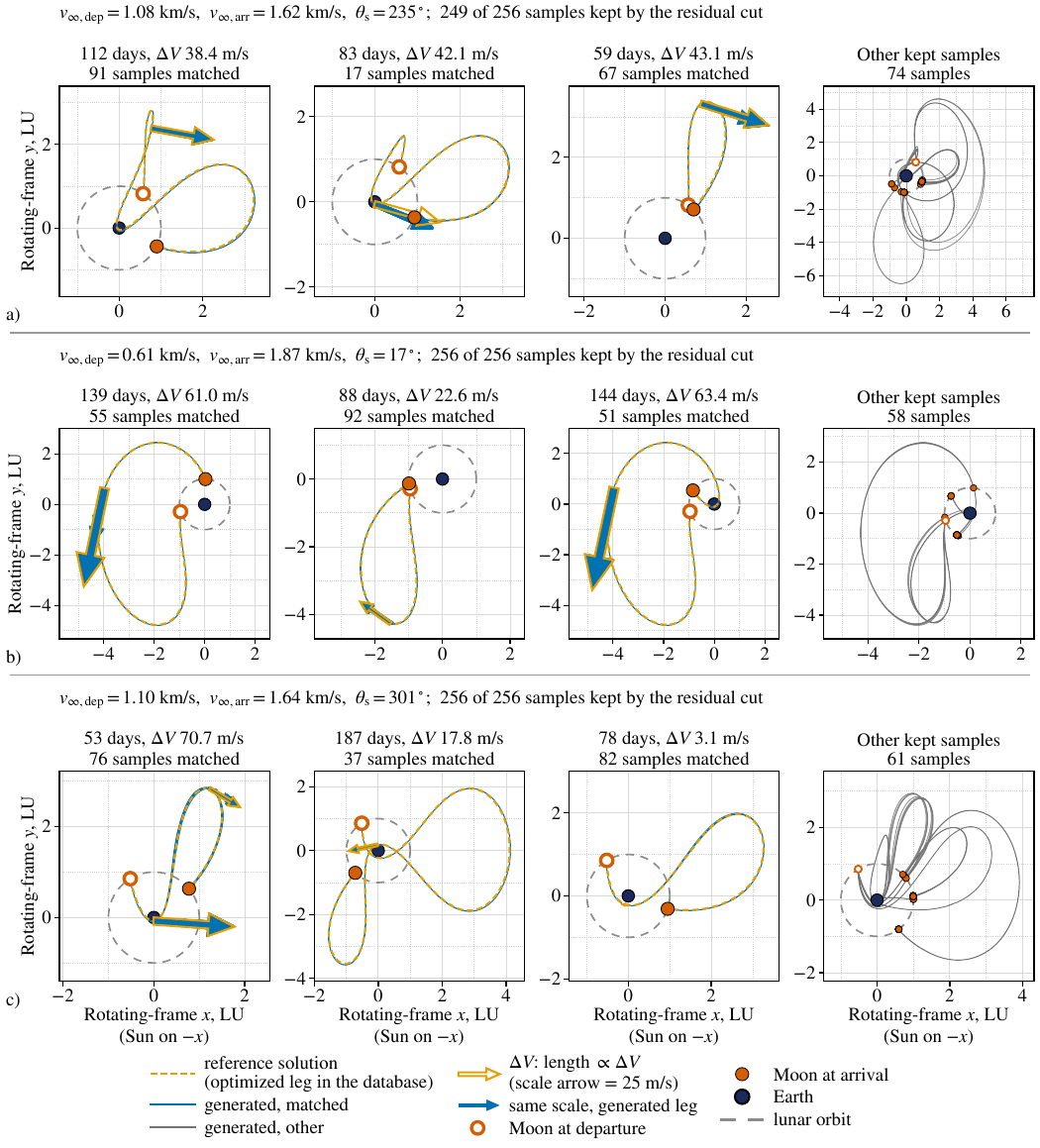}
  \caption{Generated samples at test conditions (panels at their own scales): those within 10\textsuperscript{4}~km follow their reference solutions; other kept samples are on the right.}
  \label{fig:examples}
\end{figure}

With $K=16$, $64$, and $256$ samples per condition, the surrogate recalls 83.6\% (95\% interval 81.4--85.8\%), 94.3\% (92.9--95.6\%), and 97.5\% (96.3--98.4\%) of the reference solutions (Fig.~\ref{fig:recall}).
The residual cut drops 1.0\% of the samples (800), none of which matches a reference solution, so the 1367 reference solutions that $K=256$ samples recall without it are all still recalled.
Of the kept samples, 79.1\% match a reference solution, with median differences from it of 0.41~h in flight time, 0.13~m/s in total $\Delta V$, and $0.16^\circ$ in arrival pump angle.
Figure~\ref{fig:examples} shows three test conditions with three reference solutions, drawn at random; a sample is plotted as matched under the same match threshold of $10^4$~km as the recall.
The kept samples of a condition are spread over the families of its reference solutions, as Fig.~\ref{fig:fm_concept}b illustrates:
over the 1333 families of the 244 conditions with more than one family, a family's share of the kept samples differs from its share of the reference solutions by a median of 5 percentage points.
Recall grows with $K$ because some solutions are sampled less often.
Counted over all 1407 reference solutions instead of averaged over the conditions, recall with $K=16$ is 76.8\%:
67.3\% for the 7.6\% of the solutions with two to four impulses and 77.5\% for those with one;
with $K=256$, these are 88.8\% and 97.8\%.

\begin{table}[hbt!]
  \caption{\label{tab:ablation} Samples kept and recall at the test conditions with one part of the surrogate or the postprocessing removed}
  \centering
  \small
  \begin{tabularx}{0.5\textwidth}{@{}>{\raggedright\arraybackslash}X r r r r@{}}
    \hline\hline
    Configuration & Samples & \multicolumn{3}{c}{Recall at $K$, \%} \\
    & kept, \% & 16 & 64 & 256 \\
    \hline
    With all parts & 99.0 & 83.6 & 94.3 & 97.5 \\
    Without the learned term of the decoder & 4.6 & 0 & 0 & 0 \\
    Without the flow matching model (noise decoded) & 2.8 & 0 & 0.4 & 0.8 \\
    Without the boundary enforcement & 98.5 & 83.7 & 94.3 & 97.5 \\
    \hline\hline
  \end{tabularx}
\end{table}
The learned term of Eq.~\eqref{eq:decoder} is needed (Table~\ref{tab:ablation}) although the discarded components carry only 0.035\% of the variance:
the first term alone decodes the latent vectors of the test legs with a median unscaled residual $\max_j|\rho_j|$ of 0.22, which the learned term lowers to 0.017.
With Gaussian noise decoded in place of the latent vectors sampled by the flow matching model, 2.8\% of the samples are kept and recall with $K=256$ is 0.8\% (Table~\ref{tab:ablation}).
Outside Table~\ref{tab:ablation}, a flow matching model of width 1024, trained directly on the 779 standardized components without the decoder (1.12~million steps on another split that also held out the test points), passes none of its samples through the cut, and with 64 Heun steps and no cut none matches a reference solution.
The boundary enforcement barely changes recall; Sec.~\ref{sec:tourcmp} gives its effect on the tour searches.

\subsubsection{Comparison with Retrieval of Stored Legs}
\label{sec:retrieval}
A baseline without learning is retrieval of stored legs:
for a queried condition, it returns up to $K$ legs of the training conditions nearest to it in $(v_{\infty,\mathrm{dep}},v_{\infty,\mathrm{arr}},\sin\theta_\mathrm{s},\cos\theta_\mathrm{s})$ standardized over the training legs, in order of distance.
A retrieved leg is first moved to the queried condition:
it is rotated about the Earth by the difference in solar phase, and the boundary enforcement (Sec.~\ref{sec:postproc}) places its ends at the Moon with the queried departure and arrival $v_\infty$.
The residual cut is not applied to the retrieved legs because it could only lower their recall: it would remove 2.0\% of the 256 nearest legs per condition and 0.6\% of the 64 nearest.

With $K=256$, the samples recall 97.5\% of the reference solutions and the retrieved legs 13.1\%, a difference of 84 percentage points (95\% interval 81--87, paired over the conditions; Fig.~\ref{fig:recall}).
A reference solution lies a median of 810~km from the closest kept sample and 23{,}600~km from the closest retrieved leg (conditions weighted equally, as in the recall), and the difference in recall exceeds 50 points for thresholds from 1000 to 20{,}000~km and falls to 2.2 points at 100{,}000~km, where the retrieved legs recall 96.7\%.
The match threshold does not mark the edge of a solution's basin of convergence:
of 100 retrieved legs and 100 samples that lie 50{,}000 to 100{,}000~km from a reference solution, 86 and 23, respectively, return to it when reoptimized by SNOPT as in Sec.~\ref{sec:recall}.
Of the rest, 4 retrieved legs and 65 samples converge to an optimum that the database does not hold (Sec.~\ref{sec:database}), and 10 and 12, respectively, are not solved.
Recall therefore measures how close a leg is as generated, not whether an optimizer could reach the solution from it.

\subsubsection{Computation Time and Storage}
\label{sec:cost}

On the graphics processor of one NVIDIA GH200, %
querying one condition alone for $K=256$ samples, including the generation of their noise vectors, takes 6.6~ms up to the residual cut (median of 100 test conditions), and correcting its kept samples by Eq.~\eqref{eq:gn}, with at most 15 iterations, takes 21~ms more.
On one Xeon CPU Max 9480 core, a database optimization from a ballistic leg took 165~s of processor time on average and returned at most one optimized leg.
To answer a query, the surrogate needs its two networks and the principal-component map, 55 million parameters or 0.22~GB, whereas retrieval needs the collocation vectors of all 1.1 million training legs, 3.5~GB, both in single precision.

\subsection{Application Examples in Tour Design}
\label{sec:tours}
Unless stated otherwise, the beam searches follow Tables~\ref{tab:search} and \ref{tab:tours}; the seed of a search sets the draw of its arrival targets and of the surrogate's noise.
The three goals are benchmarks modeled on cited missions, not measures of their performance:
a capture that lowers the final $v_\infty$ at the Moon without orbit insertion, as for EQUULEUS bound for an Earth--Moon L2 halo orbit~\cite{Yarnoz2016};
an Earth escape to a characteristic energy $C_3=2.64$~km$^2$/s$^2$, rounded from the hyperbolic excess speed of 1.624~km/s relative to the Earth that is reached after four lunar flybys in the 2022 baseline trajectory of the asteroid mission DESTINY$^+$~\cite{OzakiDestiny2022};
and the largest $v_\infty$ at a flyby, one of the three scenarios based on the microspacecraft GEO-X~\cite{Sekine2025}.
\begin{table}[hbt!]
  \caption{\label{tab:search} Settings of the beam searches}
  \centering
  \small
\begin{tabularx}{0.5\textwidth}{@{}l>{\raggedright\arraybackslash}X@{}}
    \hline\hline
    Item & Value \\
    \hline
    Beam & $B=32$ partial tours per depth, each with $v_\infty$ in 0.4--2.2~km/s expanded at $M=32$ or more arrival targets (Appendix~B), $K=64$ samples each \\
    Bins for merging samples & 6~h, 20~m/s, and $5^\circ$ in flight time, total $\Delta V$, and each pump angle; one sample kept per bin and condition \\
    Bins of the flyby state & 0.02~km/s, $10^\circ$, and $15^\circ$ in $v_\infty$, $\theta_\mathrm{s}$, and $\alpha$, for the Pareto filter \\
    Selection bins & 0.08~km/s in $v_\infty$; for half of the beam, also $30^\circ$ in $\theta_\mathrm{s}$ \\
    Corrected per depth & $3B$ best-ranked candidates and $4B$ best goal-meeting ones \\
    Correction & up to 30 iterations, to $\max_j|\rho_j|\le10^{-9}$; converged if $\le10^{-6}$ (0.38~km and 1.0~mm/s in position and velocity); Eq.~\eqref{eq:gn} solved by Cholesky factorization of the phase blocks and a Schur complement, each block's diagonal raised by $10^{-15}$ ($10^{-10}$ on failure) times its mean, a term left out of Eq.~\eqref{eq:gn} \\
    Step length and damping & $\beta$ halved from 1 to 1/32 until $\|\bm\rho\|$ decreases; if none does, $\lambda$ set to $10^{-10}$ from zero or else multiplied by 100; $\lambda$ divided by 10 after a decrease; $0.99\times10^{-4}\le\Delta s_k\le\max(8,\Delta s_k^0)$, with $\Delta s_k^0$ the initial width \\
    \hline\hline
  \end{tabularx}
\end{table}

\begin{table}[hbtp]
  \caption{\label{tab:tours} Tour examples modeled on the cited references: problems, search rules, and results of the beam searches}
  \centering
  \small
  \setlength\tabcolsep{4pt}
  \begin{tabularx}{\textwidth}{@{}>{\raggedright\arraybackslash}p{1.8in}*{3}{>{\raggedright\arraybackslash}X}@{}}
    \hline\hline
    Item & Capture~\cite{Yarnoz2016} & Escape~\cite{OzakiDestiny2022} & Largest $v_\infty$~\cite{Sekine2025} \\
    \hline
    Initial solar phase & $6.39^\circ$ & 12 values, $30^\circ$ apart & $180^\circ$ \\
    Initial $v_\infty$ & 0.8~km/s & 1.0~km/s & 0.604~km/s \\
    Initial incoming signed pump angle & $154.7^\circ$ & $146.2^\circ$ & $180^\circ$ \\
    Tour ends at & $v_\infty\leq0.45$~km/s & $C_3\geq2.64$~km$^2$/s$^2$ & Any flyby \\
    Objective & Least final $v_\infty$ & Least $\sum\Delta V$ & Largest $v_\infty$ at a flyby \\
    Flight-time limit & 365~days & 180~days & Last leg starts by day 730.5 \\
    Legs & Ballistic & Impulsive & Ballistic \\
    Minimum perigee radius & 10{,}000~km & 6600~km & 6600~km \\
    Minimum lunar flyby altitude & 200~km & 100~km & 100~km \\[3pt]
    Score of a partial tour & $\sum\Delta V$ plus 20~m/s per km/s of $v_\infty$ above 0.45~km/s & $\sum\Delta V$ plus 5~m/s per km$^2$/s$^2$ of $C_3$ below 2.64~km$^2$/s$^2$ & $-\max(v_\infty,\hat v_\infty)$, with $\hat v_\infty$ the highest target whose best admitted total $\Delta V$ is at most 1~m/s \\
    Targets for expansion & $v_{\infty,\mathrm{arr}}<v_\infty+0.05$~km/s & $v_{\infty,\mathrm{arr}}>v_\infty-0.05$~km/s & All \\
    Targets that can end the tour & $v_{\infty,\mathrm{arr}}\le0.45$~km/s & $v_{\infty,\mathrm{arr}}\ge1.153$~km/s, the least $v_\infty$ from which a flyby reaches $C_3=2.64$~km$^2$/s$^2$ & All; those with $v_{\infty,\mathrm{arr}}\ge v_\infty+0.2$~km/s favored when targets are drawn (Appendix~B) \\[3pt]
    With the surrogate & & & \\
    \quad Objective, median (range)\textsuperscript{a} & 0.176 (0.126--0.178)~km/s & 0.62 (0.092--42.7)~m/s & 2.354 (2.338--2.372)~km/s \\
    \quad Time per search\textsuperscript{b} & 3.2--5.1~s & 1.6--3.6~s & 8.9--10.8~s \\
    In the cited reference & & & \\
    \quad Objective & About 0.2~km/s (2~legs) & --- & 2.25~km/s (3~legs, 394~days) \\
    \hline\hline
  \end{tabularx}
  \par\smallskip
  {\footnotesize \leftskip=0pt \rightskip=0pt \parfillskip=0pt plus 1fil
\textsuperscript{a}Best tour of each of 20, 36, and 20 searches that differ in the seed (for the escape, three at each of 12 initial solar phases).
  \textsuperscript{b}After loading and warm-up of 27.4, 23.3, and 27.7~s, once for all the searches of a goal.
  \par}
\end{table}

\subsubsection{Correction in the Beam Search}
\label{sec:correction}

\begin{figure}[hbt!]
  \centering
  \includegraphics[width=0.5\textwidth]{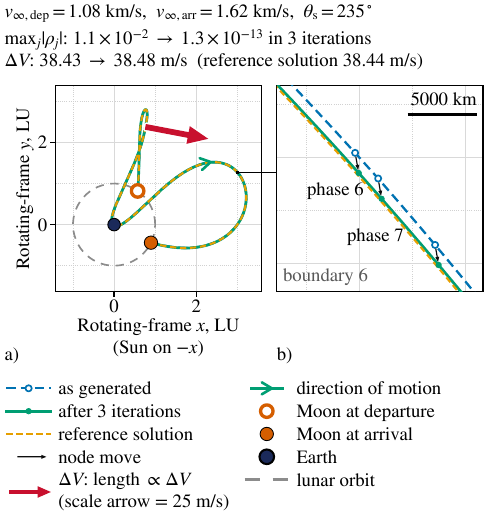}
  \caption{Correction by Eq.~(\ref{eq:gn}) of one sample at a test condition: a) whole leg; b) magnified where phases 6 and 7 meet.}
  \label{fig:correction}
\end{figure}

Figure~\ref{fig:correction} shows the correction by Eq.~\eqref{eq:gn} of one sample at the test condition of Fig.~\ref{fig:examples}a, the matched kept sample whose scaled residual is the median there:
in three iterations, $\max_j|\rho_j|$ falls from $1.1\times10^{-2}$ to $1.3\times10^{-13}$, and the root-mean-square distance to the matched reference solution falls from 1000 to 740~km.
When a second draw of 256 samples per condition at the 300 test conditions of Sec.~\ref{sec:recall} is corrected outside the search, with at most 15 iterations (30 in the searches) and without the residual cut, 99.1\% of the samples converge.
Among the kept samples of Sec.~\ref{sec:recall}, those with $\bar\rho<0.01$ converge in 99.97\% of cases and match a reference solution as generated in 90.7\%, against 83.7\% and 4.6\% for those with $0.1\le\bar\rho\le\bar\rho_\mathrm{cut}$, so the beam search keeps the sample of least scaled residual when it merges near-duplicate candidates (Appendix~B).
Samples that match the same reference solution before and after correction end with a total $\Delta V$ that differs from that of the reference solution by a median of 0.045~m/s and is above it in 98.7\% of cases.
After correction, 8.7\% of the unmatched kept samples, at 48 of the 300 conditions, become legs that pass the perigee and propagation checks (Table~\ref{tab:config}) and cost at least 1~m/s less than every reference solution there (the reference solutions are not all the local solutions, Sec.~\ref{sec:recall}).

Partial tours are ranked by their corrected values because the next leg starts from a corrected leg (Sec.~\ref{sec:search})
and ranking by the generated total $\Delta V$ would favor samples whose generated total $\Delta V$ is too low.
The capture problem of Table~\ref{tab:tours} has ballistic legs, so a variant of it was used that minimizes $\sum\Delta V$ over up to three impulsive legs.
Three searches that correct no candidate were run on this variant.
From each, the tours ranked first with one, two, and three legs were taken; these nine tours cost 0.10 to 0.30~m/s as generated.
After correction, seven of them cost 0.16 to 2.2~m/s, against 0.069 to 0.41~m/s for the best tours of the same seed and number of legs found with correction;
one did not converge;
and one was the best one-leg tour found with correction (0.11~m/s).

Correcting only the leading candidates was tested on 15 searches with three of the seeds of Table~\ref{tab:tours}: three for the capture, nine for the escape at three initial solar phases, and three for the largest $v_\infty$.
At their first three depths, every candidate that passed the residual cut and the flight-time limit, one per bin for merging samples, was also corrected, with the beams unchanged.
This full correction took about 60 times as many corrections as the search (427{,}435 against 7103).
Of these 45 depths, three in each of the 15 searches, 41 had a goal-meeting tour; at 34 of them, including all those of the largest $v_\infty$, the best tour of the search matched that of the full correction in objective (within 1~mm/s).
At the other seven, its tour was worse, by up to 0.050~km/s for the capture and 1.84~m/s for the escape.

\subsubsection{Tours for the Three Goals}
\label{sec:citedtours}

\begin{figure}[hbt!]
  \centering
  \includegraphics[width=\textwidth]{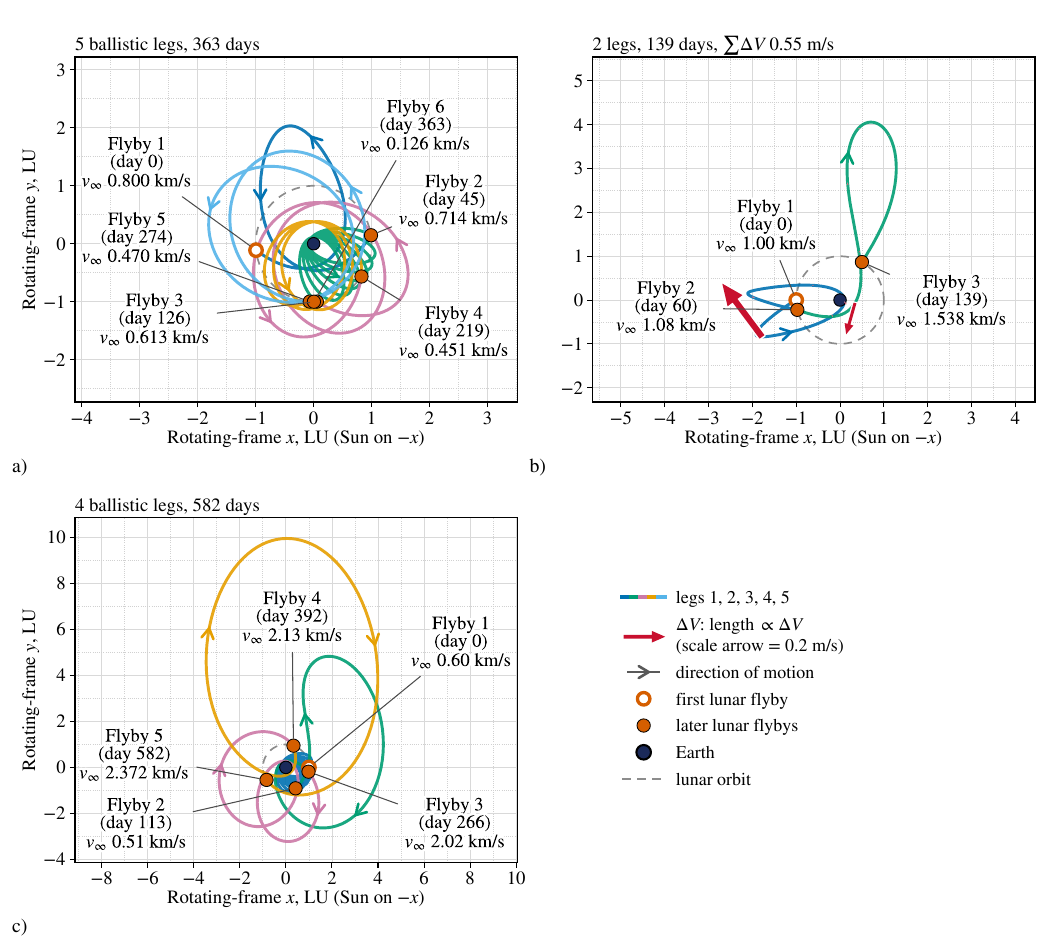}
  \caption{Best tours with two or more legs of the beam searches of Table~\ref{tab:tours}: a) capture; b) escape; c) largest $v_\infty$.}
  \label{fig:tour}
\end{figure}

\begin{figure}[hbt!]
  \centering
  \includegraphics[width=0.5\textwidth]{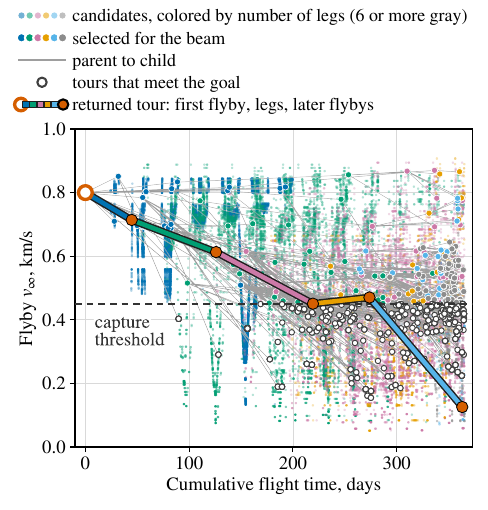}
  \caption{Capture search of Fig.~\ref{fig:tour}a: candidates at their generated values; partial tours selected for the beam and tours meeting the goal after correction.}
  \label{fig:search}
\end{figure}

Beam searches with the surrogate meet the three goals (Table~\ref{tab:tours} and Fig.~\ref{fig:tour}).
The search of Fig.~\ref{fig:search} returns the five-leg tour of Fig.~\ref{fig:tour}a (0.126~km/s after 363~days).
On the way, it finds one- and two-leg tours ending at 0.373~km/s after 156~days and at 0.189~km/s, against about 0.44 and 0.2~km/s in Ref.~\cite{Yarnoz2016} (its Fig.~9).

All 36 escape searches meet the goal within 180~days with one to three legs (Fig.~\ref{fig:tour}b shows the best with two or more);
the problem starts from a chosen incoming direction and ignores launch and phasing.
The searches for the largest $v_\infty$, a problem posed in the same kind of model by Ref.~\cite{Sekine2025}, end at 2.338 to 2.372~km/s, the best with the four-leg tour of Fig.~\ref{fig:tour}c after 582~days.
Within 394~days, every search exceeds the 2.25~km/s of Sekine et al.~\cite{Sekine2025} (their Fig.~12), and 11 of them return the same three-leg tour (2.348~km/s after 312~days).

\subsubsection{Tour-Level Comparison with Retrieval}
\label{sec:tourcmp}

\begin{figure}[hbt!]
  \centering
  \includegraphics[width=\textwidth]{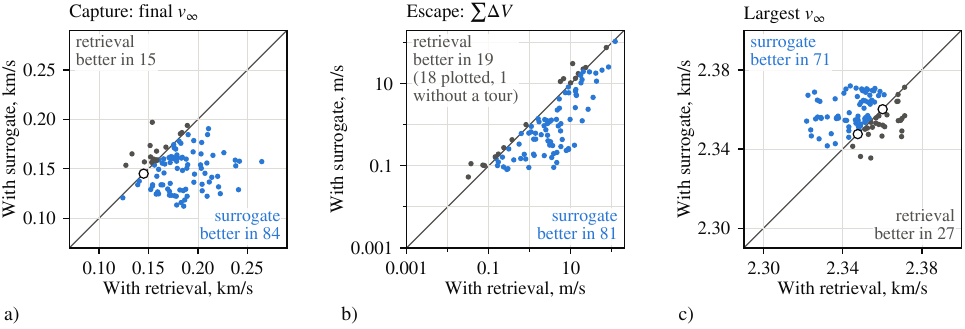}
  \caption{Best objectives of the 100 problems per goal with retrieval (x) and the surrogate (y): blue, surrogate better; gray, retrieval better; open circles, ties.}
  \label{fig:tourcmp}
\end{figure}

For each goal of Table~\ref{tab:tours}, the problem is posed again at the initial solar phases 0, 3.6, \ldots, 356.4$^\circ$ with the rest unchanged, as when tours are prepared in advance for every possible launch date (Sec.~\ref{sec:intro}).
Each of these 100 problems is searched once with the samples and once with the retrieved legs of Sec.~\ref{sec:retrieval}, with the same seed (Fig.~\ref{fig:tourcmp}).
Like the samples, the retrieved legs, 64 per condition, pass through the boundary enforcement, the residual cut (not applied in Sec.~\ref{sec:retrieval}), the checks, and the correction of the leading candidates.
The surrogate gives the better tour in 84 of the 100 capture, 81 of the 100 escape, and 71 of the 100 largest-$v_\infty$ problems and the worse one in 15, 19, and 27 (two-sided sign tests;
$p=2\times10^{-12}$, $5\times10^{-10}$, and $1\times10^{-5}$ after Holm's adjustment over the goals);
in the other problems, the two searches return tours whose objectives agree within 1~mm/s.
One of the 100 escape searches with the surrogate returns no tour and is counted as worse (not plotted in Fig.~\ref{fig:tourcmp}).
The median paired difference favors the surrogate by 0.024~km/s (95\% interval 0.017--0.035) for the capture and 0.008~km/s (0.004--0.011) for the largest $v_\infty$, and the escape's $\sum\Delta V$, paired over the 99 problems with both tours, is larger with retrieval by a median factor of 2.3 (1.6--3.1);
the intervals are from 10{,}000 bootstrap resamples of the problems, as in Sec.~\ref{sec:recall}.

A retrieved leg keeps the total $\Delta V$ and flight time of the training condition at which it was optimized, so the search ranks it by values that belong to another condition.
Retrieved legs also converge less often than the samples under the correction of Eq.~\eqref{eq:gn}.
At the test conditions of Sec.~\ref{sec:recall}, with the cut and at most 30 iterations as in the searches, 89.3\% of the retrieved legs kept among the 64 nearest converge, compared with 99.6\% of the samples kept among the first 64 drawn.
Even without the cut on retrieval, the surrogate gives the better tour in 83, 81, and 77 of the 100 problems per goal and the worse one in 16, 19, and 20.

On the same problems, removing the boundary enforcement makes the searches with the samples give a worse tour in 63, 49, and 73 of the 100 problems per goal and a better one in 36, 50, and 27 (two-sided sign tests with Holm's adjustment over the goals, $p=0.017$, $1.0$, and $1\times10^{-5}$), because the searches check and rank samples on their generated values (Appendix~B).

\FloatBarrier

\section{Conclusions}
\label{sec:conclusion}

This paper has shown that the leg optimizations inside a search for tours with solar-perturbed lunar flybys can be replaced by samples from a flow matching-based generative surrogate.
Without the surrogate, the search must optimize at least one leg per solution family at every flyby, because an optimizer reaches each family only from an initial guess inside its basin of convergence.
Within the range of its database, the surrogate generates legs of several families for each flyby, and a beam search that corrects only the leading ones assembles a tour in seconds.
The generated candidates meet the three requirements of such a search:
\begin{enumerate}
  \item They are generated quickly: a query of 256 samples for one condition took 6.6~ms on one graphics processor.
  \item They cover several families at the queried condition:
  at test conditions unseen in training, with a match threshold of $10^4$~km, the samples as generated recalled on average 97.5\% of the optimized legs, whereas 256 legs retrieved from the nearest training conditions recalled 13.1\%.
  \item They are accurate enough for a search to choose, before any optimization, the few worth refining:
  over the first three depths of 15 searches, 45 depths in all, and with the beams held fixed, correcting only the leading candidates, ranked as generated, matched the best objective of correcting every candidate (within 1~mm/s) at 34 of the 41 depths with a goal-meeting tour.
  With the surrogate, the searches found better tours than with retrieved legs in 71 to 84\% of 100 problems per goal.
\end{enumerate}

Because a search takes seconds, tours can be prepared in advance for every candidate launch date of a low-cost mission on a rideshare launch toward the Moon, as for the 100 initial solar phases per goal here, so that one is at hand when the launch date is set.

\section*{Appendix A: Networks of the Surrogate and the Residual Cut}

\begin{figure}[hbt!]
  \centering
  \includegraphics[width=0.5\textwidth]{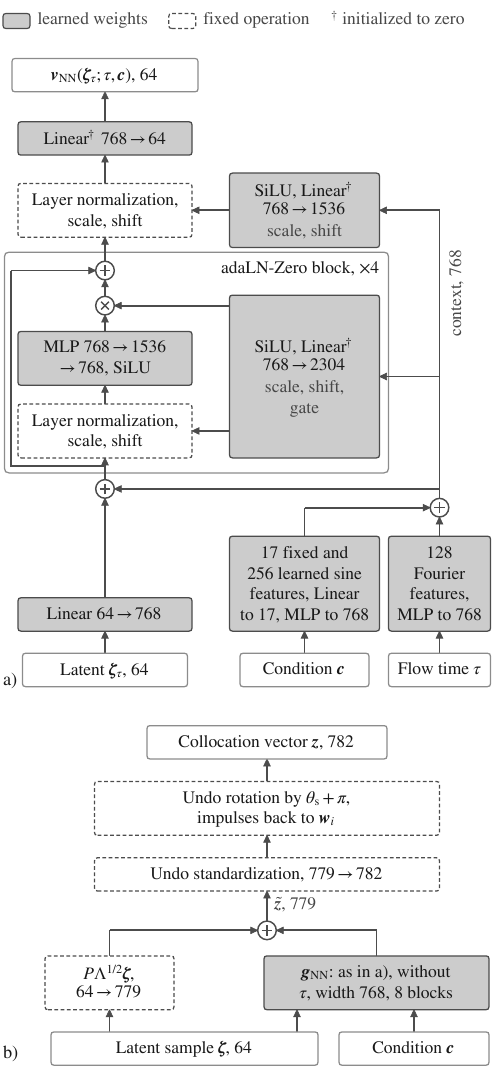}
  \caption{Networks of the surrogate: a) velocity network of the flow matching model; b) decoder.}
  \label{fig:arch}
\end{figure}

The velocity network $\bm v_\mathrm{NN}(\bm\zeta;\tau,\bm c)$ (Fig.~\ref{fig:arch}a) is trained with the loss of Eq.~\eqref{eq:cfm}, with $\tau$ drawn from a logit-normal distribution~\cite{Esser2024} (Table~\ref{tab:config}) and without preconditioning~\cite{Karras2022}.
The condition enters through 17 fixed features (the standardized $v_{\infty,\mathrm{dep}}$ and $v_{\infty,\mathrm{arr}}$, their squares and product, %
and $\sin\theta_\mathrm{s},\ldots,\sin6\theta_\mathrm{s}$ and $\cos\theta_\mathrm{s},\ldots,\cos6\theta_\mathrm{s}$) and through 256 features $\sin[8(A\hat{\bm c}+\bm\psi)]$, where the matrix $A$ and the vector $\bm\psi$ are learned and $\hat{\bm c}$ holds $\sin\theta_\mathrm{s}$, $\cos\theta_\mathrm{s}$, $v_{\infty,\mathrm{dep}}$, and $v_{\infty,\mathrm{arr}}$, each scaled to $[-1,1]$ over the training conditions.
The network $\bm g_\mathrm{NN}$ of the decoder (Fig.~\ref{fig:arch}b) is trained with a Huber loss~\cite{Huber1964} so that the decoding of Eq.~\eqref{eq:decoder} returns $\tilde{\bm z}$ of each training leg from its latent vector perturbed by Gaussian noise (Table~\ref{tab:config}).
The hyperparameters of both networks were tuned with Optuna~\cite{Akiba2019} and successive halving at validation conditions, on recall for the velocity network and on the constraint residual for the decoder.
The selected networks were then checked in tour searches on 120 problems per goal other than those of Sec.~\ref{sec:tourcmp};
no test condition was used to choose the hyperparameters.

In the boundary enforcement, the sign of $\bm u$ at arrival is the one nearer the generated node, and the velocities are scaled in Cartesian coordinates and converted back to $\bm u'$.
The changes of $(\bm u,\bm u')$ are spread over the first and last phases with weights $[(1\mp\sigma)/2]^2$ in $\sigma$, which vanish at the interior phase boundaries, and the node times are left unchanged.

The scaled residual of Sec.~\ref{sec:postproc} divides each of the 762 components of $\bm\rho$ by an empirical scale $\kappa_{(j)}$:
$\bm\kappa=(0.958,0.982,0.340,0.357,11.8)$ for $(u_1,u_2,u_1',u_2',t)$ in the defects, within 9\% of the standard deviations over the training legs;
the scales of $(u_1,u_2)$, $(u_1',u_2')$, and $t$ for the position, velocity, and time differences of Eq.~\eqref{eq:linkage};
and the smallest of them for the boundary equations.

On 300 conditions of the validation points, the largest fall in recall from that without a cut, over every threshold $\bar\rho_\mathrm{cut}$ from 0.1 up and $K=16$ to $512$, is 0.11 percentage points;
recall is counted here as agreement with a reference solution within 6~h in flight time, 20~m/s in total $\Delta V$, and $5^\circ$ in arrival pump angle.
At $\bar\rho_\mathrm{cut}=0.3$, the correction (at most 15 iterations) moves the most displaced node of a kept sample by a median of 2500~km (90th percentile 12{,}000~km);
the cut is therefore an empirical screen, not a bound on a sample's error.
The value $\bar\rho_\mathrm{cut}=0.3$, fixed before the present networks were trained, was kept;
at the test conditions, samples above it converge under Eq.~\eqref{eq:gn} less often than the kept ones (73\% against 99.3\%, with at most 15 iterations as in Sec.~\ref{sec:correction}).

\FloatBarrier
\section*{Appendix B: Beam Search Details}

A partial tour in the flyby state $(v_\infty,\alpha,\theta_\mathrm{s})$ is expanded at $M=32$ arrival targets, or at $\lfloor BM/B'\rfloor$ when only $B'<B$ partial tours can be expanded (1024 for the initial state), drawn with repetition from those of the four training points nearest to $(v_\infty,\theta_\mathrm{s})$, with differences in units of 0.05~km/s and $2^\circ$, each carrying $\Delta V_\mathrm{best}$, the best total $\Delta V$ admitted there.
A quarter of these targets are spread evenly over those that can end the tour or, for the largest $v_\infty$, over those favored (Table~\ref{tab:tours}).
The others are drawn by systematic sampling with weights $\exp[-\Delta V_\mathrm{best}/(15~\mathrm{m/s})]$.
Each drawn target is shifted at random by up to half the gap to its neighbor, so repeated draws differ.

One depth proceeds as follows (Fig.~\ref{fig:block}c):
\begin{enumerate}
  \item The surrogate draws $K$ samples at each target; those above the residual cut are discarded.
  \item With their generated values, the others must meet the perigee bound and the flyby constraint of Eq.~\eqref{eq:flyby} with their partial tour, and for the largest $v_\infty$ also a total $\Delta V$ of at most 5~m/s;
  samples of one condition in one bin of flight time, total $\Delta V$, and pump angles (Table~\ref{tab:search}) are merged into the one with the smallest scaled residual, which is dropped if its partial tour then exceeds the flight-time limit.
  \item Within bins of the flyby state (Table~\ref{tab:search}), the candidates Pareto-optimal in cumulative $\Delta V$ and flight time are ranked by the goal's score and taken in turn from selection bins.
  \item The $3B$ best-ranked candidates and the $4B$ best of those that meet the goal are corrected by Eq.~\eqref{eq:gn}; those that do not converge are dropped.
  \item Corrected legs, whose pump angles and flight times may have changed, are rechecked against the same constraints and dropped if their total $\Delta V$ exceeds 200~m/s or rose by more than 100~m/s in the correction;
  the states, cumulative $\Delta V$, flight time, and score of the others are recomputed.
  \item Tours that meet the goal are archived, and at most $B$ corrected partial tours are taken by their corrected scores in turn from the selection bins.
\end{enumerate}

In the correction of step 4 [Eq.~\eqref{eq:gn}], the scales whose squares form $S$ are the mean magnitudes of $(u_1,u_2)$ and $(u_1',u_2')$ at each collocation node and the standard deviations of the other components, both taken over about 25{,}600 database legs sampled before the split, test legs included, and 1 for the departure time, which the boundary conditions fix at zero.

The correction changes $\bm w_i$, not $\Delta\bm V_i$:
correcting $\Delta\bm V_i$ instead raised an impulse from below 0.1~m/s to above 1~m/s at some phase boundary in 5.3\% of the converged kept samples at 100 test conditions, against 0.2\% when $\bm w_i$ is corrected (at most 15 iterations).
For ballistic tours, corrected legs costing at most 5~m/s are corrected again with $\lambda=0$ and at most 40 iterations (Sec.~\ref{sec:search}); only those that converge go on to step 5.

The escape searches evaluate $C_3$ after the last flyby in the two-body approximation, $C_3=(v_\infty^2+2v_\infty\cos\alpha_\mathrm{out}-1)$~VU$^2$, with $\alpha_\mathrm{out}$ the pump angle within $\delta_\mathrm{max}$ of the incoming one and nearest to 0 [Eq.~\eqref{eq:flyby}];
for the propagated last flybys of the 36 escape tours of Table~\ref{tab:tours}, this approximation gives 2.67 to 3.00~km$^2$/s$^2$.

\section*{Data Availability}

The leg database with its split and evaluation conditions will be published at \url{https://doi.org/10.5281/zenodo.23258380}.

\section*{Funding Sources}

This work was supported by JST SPRING, Grant Number JPMJSP2108, and JSPS KAKENHI Grant Number JP25K03123.

\section*{Acknowledgments}

This research is partially supported by Initiative on Recommendation Program for Young Researchers and Woman Researchers, Information Technology Center, The University of Tokyo.

The authors conceived and directed this research, verified all of its results, and are responsible for its content.
They used Claude Code (Anthropic) to help prepare and revise the text and to help with coding and debugging, including the figure scripts.

\bibliography{references}

\end{document}